\pdfoutput=1
\documentclass{article}

\usepackage{microtype}
\usepackage{graphicx}
\usepackage{subcaption}
\usepackage{booktabs}
\usepackage{multirow}
\usepackage{hyperref}

\usepackage[preprint]{icml2027}

\usepackage{amsmath}
\usepackage{amssymb}
\usepackage{mathtools}
\usepackage{amsthm}
\usepackage[capitalize,noabbrev]{cleveref}

\theoremstyle{plain}

\theoremstyle{definition}

\theoremstyle{remark}

\icmltitlerunning{CA-VAL: Can Language Models Themselves Provide Reliable Step-Level Credit Assignment Signals?}

\begin{document}

\twocolumn[
\icmltitle{CA-VAL: Can Language Models Themselves Provide Reliable \\Step-Level Credit Assignment Signals?}

\icmlsetsymbol{equal}{*}
\icmlsetsymbol{corresponding}{\textdagger}

\begin{icmlauthorlist}
\icmlauthor{Yingguo Gao}{ant,equal,corresponding}
\icmlauthor{Zhitong Dong}{seu,equal}
\icmlauthor{Jicai Pan}{ant}
\icmlauthor{Jingting Ding}{ant,corresponding}
\icmlauthor{Jinjie Gu}{ant}
\end{icmlauthorlist}

\icmlaffiliation{ant}{Ant Group}
\icmlaffiliation{seu}{Southeast University}
\icmlcorrespondingauthor{Yingguo Gao}{yingguo.gyg@antgroup.com}
\icmlcorrespondingauthor{Jingting Ding}{yimou.djt@antgroup.com}

\icmlkeywords{Credit Assignment, Reinforcement Learning for LLMs, Mathematical Reasoning, Process Supervision, Monte Carlo Evaluation}

\vskip 0.3in
]

\printAffiliationsAndNotice{\icmlEqualContribution\textsuperscript{\textdagger}Corresponding authors. }

\begin{abstract}
While reinforcement learning with verifiable rewards (RLVR) has achieved remarkable success in language model reasoning, it still lacks fine-grained credit assignment. To bridge this gap, recent methods extract self-derived credit signals directly from the policy itself, such as token entropy, on-policy self-distillation (OPSD), and answer-belief probes, as training-free proxies for token- or step-level credit. Yet can signals derived from the model itself genuinely provide reliable credit assignment? To investigate this question, we introduce \textsc{CA-VAL}, a benchmark for systematically evaluating self-derived credit signals at the step level. \textsc{CA-VAL} evaluates each signal along two complementary axes: (i) whether it faithfully captures a step's oracle advantage (its contribution to final-answer success, estimated via independent Monte Carlo rollouts), and (ii) whether it identifies mathematically erroneous reasoning steps. Across $\sim$3,000 candidate steps from $\sim$200 math problems and two models, existing self-derived signals struggle on both fronts. On our primary OLMo-3-7B common evaluation set, even the best signal reaches a within-prefix correlation of only $0.246$ with the Monte Carlo advantage estimate and at most $54.5\%$ balanced accuracy at predicting advantage direction, while specialized credit signals do no better than plain likelihood at catching erroneous steps. Taken together, our findings suggest that the empirical gains of such methods may stem from mechanisms other than accurate credit assignment.
\end{abstract}


\section{Introduction}
\label{sec:intro}

Reinforcement learning with verifiable rewards (RLVR) has emerged as a central paradigm for advancing the mathematical and logical reasoning capabilities of large language models (LLMs)~\citep{shao2024deepseekmath,jaech2024o1,guo2025deepseekr1}. However, RLVR relies on sparse, trajectory-level outcome rewards that assign identical feedback to every token and intermediate step in a response. This leaves \emph{credit assignment}, a classic bottleneck in reinforcement learning~\citep{minsky1961steps,sutton1984temporal,schulman2016gae,arjonamedina2019rudder}, largely unresolved, as helpful and flawed intermediate steps receive the same trajectory-level signal~\citep{lightman2023lets,kazemnejad2024vineppo,setlur2024rewarding}.

Training dedicated Process Reward Models (PRMs) mitigates sparse feedback~\citep{lightman2023lets,wang2024mathshepherd,setlur2024rewarding}, but incurs substantial annotation or rollout-labeling overhead and remains vulnerable to reward hacking under policy shift. Consequently, a growing body of work seeks to extract fine-grained credit signals \emph{directly from the language model itself}, without training an external PRM. These self-derived credit signals fall into three main families: (i) \textbf{model-intrinsic uncertainty signals} derived from ordinary forward passes, including token log-probabilities, predictive entropy, and the Relative Surprisal Index (RSI)~\citep{huang2026direction,wang2025beyond8020,lv2026rsi,yeo2026eapo}; (ii) \textbf{on-policy self-distillation (OPSD) with privileged context}, which contrasts a policy's unconditioned predictions against the same model conditioned on ground-truth answers or reference rollouts, as in OPSD, SDPO, RLSD, CPO, and RLCSD~\citep{zhao2026opsd,hubotter2026sdpo,yang2026rlsd,pan2026rlcsd,xu2026cpo}; and (iii) \textbf{step-boundary answer-belief probes}, exemplified by DCSD~\citep{li2026dcsd}, which track how an intermediate step shifts the model's predictive belief over candidate final answers at the step boundary.

Despite their growing adoption, existing methods justify self-derived credit signals almost exclusively through end-to-end RL training gains, leaving the core validation loop unclosed: they rarely verify whether downstream improvements actually arise from accurate credit assignment rather than secondary optimization, regularization effects, or other confounding factors. Answering the fundamental question of whether language models themselves can provide reliable credit assignment therefore requires a direct, training-free evaluation of the signals themselves. To the best of our knowledge, while existing benchmarks evaluate trained reward models on response-level preferences~\citep{lambert2024rewardbench} or assess external PRMs and LLM critics on static step-error localization~\citep{zheng2024processbench,song2025prmbench}, no prior benchmark directly validates whether self-derived credit signals faithfully track both a step's oracle advantage ($Q - V$) and local mathematical correctness.

\begin{figure*}[t]
\centering
\includegraphics[trim=1pt 1pt 1pt 1pt,clip]{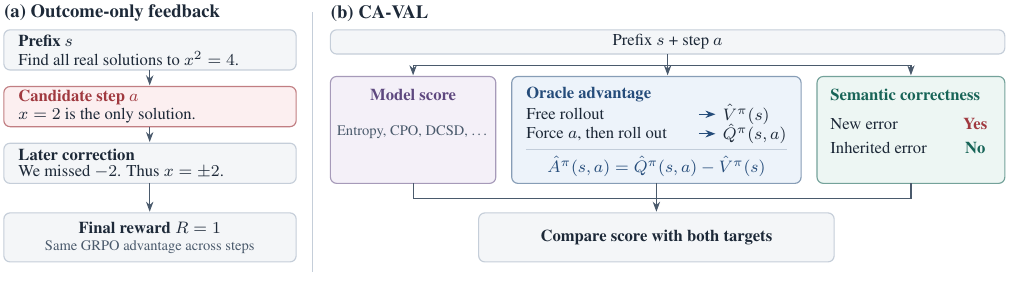}
\caption{\textbf{Auditing credit assignment at a reasoning step.}
An illustrative rollout recovers from a local error.
\textsc{CA-VAL} compares the highlighted step's score with policy-specific
Monte Carlo advantage and semantic error labels on the same candidate text.}
\label{fig:overview}
\end{figure*}

To close this gap, we introduce \textsc{CA-VAL} (\textbf{C}redit \textbf{A}ssignment \textbf{Val}idation), a benchmark for directly evaluating self-derived credit signals on mathematical reasoning (\Cref{fig:overview}). Because a step's effect on final-answer success can diverge from its local mathematical validity, \textsc{CA-VAL} evaluates the same candidate steps along two complementary axes: (i) alignment with oracle step-level advantage, testing whether a signal faithfully tracks $A(s,a) = Q(s,a) - V(s)$ estimated via Monte Carlo rollouts, and (ii) step-level semantic correctness, testing whether a signal can identify erroneous reasoning steps. Our evaluation spans $\sim$3,000 candidate steps from $\sim$200 bilingual math problems across two open-weight models, OLMo-3-7B-Instruct~\citep{olmo3} and Qwen3-8B~\citep{qwen3}, comparing 10 self-derived credit signals.

Our main contributions are threefold:
\begin{itemize}
    \item \textbf{First direct validation benchmark (\textsc{CA-VAL}).} To our knowledge, \textsc{CA-VAL} is the first benchmark dedicated to directly evaluating self-derived credit signals, separating signal fidelity from confounding RL training dynamics across $\sim$200 math problems and $\sim$3,000 candidate steps.
    \item \textbf{Dual-axis evaluation protocol.} We evaluate the same candidate steps jointly on alignment with Monte Carlo oracle advantage estimates ($Q - V$) and step-level error identification, decoupling outcome utility from local mathematical validity.
    \item \textbf{Comprehensive evaluation of 10 signals.} On our primary OLMo-3-7B common evaluation set, existing self-derived signals correlate weakly with Monte Carlo advantage (peak within-prefix Pearson $0.246$; at most $54.5\%$ direction balanced accuracy), fail to outperform plain likelihood on step-correctness ranking, and vary substantially across models.
\end{itemize}

\section{The CA-VAL Evaluation Protocol}
\label{sec:protocol}

\textsc{CA-VAL} is a training-free evaluation protocol that directly validates self-derived credit signals along two complementary axes, step-level oracle advantage and local step-level semantic correctness, under a unified framework.

\subsection{Benchmark Construction}
\label{sec:benchmark_setup}

\textbf{Why Step-Level Instead of Token-Level?}\enspace
We evaluate credit signals at the level of a \emph{complete mathematical reasoning step} rather than a single token for two reasons: controlling \emph{Monte Carlo oracle noise} while preserving compatibility with token-level signals. At a fixed prefix, alternative next tokens often differ only in phrasing, notation, or incomplete fragments, yielding tiny underlying advantages $Q(s,a) - V(s)$ that are easily drowned out by Monte Carlo sampling variance. Elevating the action to a complete reasoning step (e.g., choosing a theorem, setting up an equation, or applying an algebraic transformation) amplifies causal separation above oracle noise, while still allowing token-level signals to be scored by aggregating over the step's token span.

\textbf{Problem Selection.}\enspace
Problem selection follows two principles: \emph{non-trivial difficulty} and \emph{linguistic diversity}. First, we exclude degenerate problems that the policy either almost always solves or almost never solves, since step advantages collapse toward zero at both extremes; we instead retain verifiable math problems spanning intermediate difficulty levels. Second, to avoid single-language bias, we construct a balanced bilingual pool of English and Chinese problems with verified ground-truth answers.

\textbf{Prefix (State) Selection.}\enspace
State construction follows \emph{boundary integrity} and \emph{exact baseline identity}. Every state $s = (q, \text{prefix})$ must terminate at a clean reasoning-step boundary rather than mid-expression, with any mid-step cut completed to its boundary first. Candidate continuations are grouped under state $s$ if and only if their raw prefix token sequences match identically, guaranteeing a strictly shared baseline $V(s)$.

\textbf{Action (Candidate Step) Selection.}\enspace
Candidate actions $a$ at each state $s$ are selected for \emph{semantic distinctness} and \emph{step completeness}. Because surface string differences still admit paraphrases, variable renamings, or equivalent algebraic rewrites, we apply a two-round LLM review (including an order-reversed pairwise check) to filter out equivalent rewrites, vague plans, and incomplete fragments, retaining a maximal pairwise-distinct set of 2--4 valid next steps per state.

This pipeline yields \textbf{173 bilingual math problems} (90 English, 83 Chinese), \textbf{1,330 states}, and \textbf{2,946 candidate steps} (1,954 unordered sibling pairs). Baseline and candidate continuations share an identical 8,192-token generation budget, with the forced step counted against the budget.

\subsection{Monte Carlo Advantage Oracle}
\label{sec:axis1_mc}

\textbf{Theoretical Step-Level Advantage.}\enspace
Following prior formulations of LLM reasoning as a finite-horizon, undiscounted Markov decision process ($\gamma = 1$)~\citep{kazemnejad2024vineppo,setlur2024rewarding}, we model step-level mathematical reasoning under a frozen policy $\pi_\theta$ with zero intermediate reward and a binary terminal outcome reward $R(\tau) = \mathbb{I}[\text{correct}(\tau)] \in \{0, 1\}$. Given a reasoning state $s = (q, \text{prefix})$ and a candidate next step $a$, transitions deterministically append $a$ to the prefix ($s' = s \oplus a$). The state value and action-value functions under $\pi_\theta$ therefore reduce to conditional completion pass rates:
\begin{align}
    V^{\pi_\theta}(s) &= \mathbb{E}_{\tau \sim \pi_\theta(\cdot \mid s)}\!\left[R(\tau)\right], \\
    Q^{\pi_\theta}(s,a) &= \mathbb{E}_{\tau \sim \pi_\theta(\cdot \mid s \oplus a)}\!\left[R(\tau)\right].
\end{align}
Accordingly, the oracle step-level advantage is
\begin{equation}
    A^{\pi_\theta}(s,a) = Q^{\pi_\theta}(s,a) - V^{\pi_\theta}(s),
\end{equation}
which measures the exact change in $\pi_\theta$'s success probability caused by committing to step $a$ instead of sampling freely from $s$. Because both terms are expectations over on-policy continuations, $A^{\pi_\theta}(s,a)$ can be estimated directly and unbiasedly via Monte Carlo (MC) rollouts without training a critic. Moreover, $A^{\pi_\theta}(s,a)$ is a theoretically grounded target for policy improvement: by the policy gradient theorem and Rao-Blackwellization~\citep{sutton1999policy,schulman2016gae}, replacing trajectory-level outcome returns $R(\tau)$ with the conditional expectation $Q^{\pi_\theta}(s,a) - V^{\pi_\theta}(s)$ yields an unbiased gradient estimator with strictly lower variance whenever downstream completions remain stochastic, while the performance difference lemma~\citep{kakade2002approximately} guarantees monotonic improvement when probability mass shifts toward positive-advantage steps. Prior work further confirms that step-level advantage supervision improves sample efficiency theoretically~\citep{setlur2024rewarding} and delivers substantial end-to-end math reasoning gains when estimated via MC rollouts~\citep{kazemnejad2024vineppo}, motivating $A^{\pi_\theta}(s,a)$ as the gold-standard target for evaluating training-free self-derived proxies.

\textbf{Monte Carlo Estimation.}\enspace
To estimate $V^{\pi_\theta}(s)$ and $Q^{\pi_\theta}(s,a)$ for a frozen policy $\pi_\theta$, we draw $M$ on-policy continuations per baseline or candidate actions (we set $M = 512$ in our experiments):
\begin{align}
    \hat{V}_r(s) &= \frac{1}{M}\sum_{m=1}^{M} R\!\left(\tau_m^{(r)}\right), \quad \tau_m^{(r)} \sim \pi_\theta(\cdot \mid s), \\
    \hat{Q}_r(s,a) &= \frac{1}{M}\sum_{m=1}^{M} R\!\left(\tilde{\tau}_m^{(r)}\right), \quad \tilde{\tau}_m^{(r)} \sim \pi_\theta(\cdot \mid s \oplus a),
\end{align}
yielding the empirical advantage target $\hat{y}_r(s,a) = \hat{Q}_r(s,a) - \hat{V}_r(s)$. To verify estimation stability and establish reliable advantage directions, we run two independent MC rounds $r \in \{A, B\}$ with strictly non-overlapping random seeds within every prompt: Round A serves as the primary reference while Round B serves as an independent replication.

\textbf{Consensus Direction Oracle.}\enspace
To test whether a signal's raw sign predicts positive or negative credit without arbitrary dead-zone cutoffs, we compute a pointwise 95\% Newcombe--Wilson confidence interval $[L_r, U_r]$ for $\hat{Q}_r(s,a) - \hat{V}_r(s)$~\citep{newcombe1998interval} separately in each round. A candidate is labeled $+$ if $L_r > 0$, $-$ if $U_r < 0$, and \texttt{unknown} otherwise (indicating statistical indeterminacy at sample size $M$, rather than a zero underlying advantage). Candidates enter the \textbf{consensus direction oracle} if and only if both rounds are determined and agree in sign. All valid candidates (including \texttt{unknown} ones) are retained for continuous and ranking metrics to avoid selection bias.

\textbf{Final-Answer Grading.}\enspace
Rule-based math verifiers frequently suffer from false negatives on mathematically equivalent variations, such as reversed inequalities, interval versus inequality notation, LaTeX radical forms, unit conversions, and multi-box outputs. To avoid these extraction and equivalence failures, all rollouts are graded by \texttt{qwen3.8-flash} (non-thinking) under a strict JSON final-answer schema with an exact numeric equivalence fallback (validation details in \Cref{app:judge_audit}).

\subsection{Step-Level Semantic Correctness}
\label{sec:axis2_semantic}
Policy-specific oracle advantage ($Q^{\pi_\theta} - V^{\pi_\theta}$) and local mathematical validity can conflict: a valid step may reduce a weak policy's completion pass rate, whereas a flawed step may still yield the correct final answer. To decouple outcome utility from step-level correctness, we independently annotate all 2,946 candidate steps without access to MC outcomes, $Q-V$, or signal scores along two axes: (i) \texttt{new\_error}, whether the step itself introduces an unrecovered mathematical or logical flaw; and (ii) \texttt{inherited\_error}, whether it materially relies on an error already present in the prefix. Each candidate is jointly annotated by GPT-6.1 sol and Gemini 4 hydrogen, taking their consensus labels (with unresolved cases excluded from evaluation).

\subsection{Evaluation Metrics}
\label{sec:metrics}
For each state $s$, let $\mathcal{A}(s)$ denote its set of valid candidate steps, let $x_{sa} \in \mathbb{R}$ denote the scalar score assigned by a self-derived signal to candidate $a \in \mathcal{A}(s)$, and write $\hat{Q}_{sa}$, $\hat{V}_s$, and $\hat{y}_{sa} = \hat{Q}_{sa} - \hat{V}_s$ for the MC value and advantage estimates. We evaluate each signal using four primary metrics, three for advantage alignment and one for semantic correctness:
\begin{itemize}
    \item \textbf{Within-State Centered Pearson.} Over states with $|\mathcal{A}(s)| \ge 2$, let $\bar{x}_s = \frac{1}{|\mathcal{A}(s)|}\sum_{a \in \mathcal{A}(s)} x_{sa}$ (and analogously $\bar{\hat{y}}_s$) denote within-state means. We compute the Pearson correlation between the centered scores $x'_{sa} = x_{sa} - \bar{x}_s$ and centered advantages $y'_{sa} = \hat{y}_{sa} - \bar{\hat{y}}_s$, where centering cancels the shared baseline $\hat{V}_s$ and state-level offsets to isolate sibling differentiation.
    \item \textbf{Strict Pairwise Ranking Accuracy.} Across unordered sibling pairs $\{a, b\} \subseteq \mathcal{A}(s)$ ($a \neq b$) with non-tied empirical MC counts ($\hat{Q}_{sa} \neq \hat{Q}_{sb}$) and non-tied scores ($x_{sa} \neq x_{sb}$), we compute the fraction of pairs satisfying $\operatorname{sign}(x_{sa} - x_{sb}) = \operatorname{sign}(\hat{Q}_{sa} - \hat{Q}_{sb})$, where $\operatorname{sign}(\cdot) \in \{-1, 0, +1\}$.
    \item \textbf{Natural Zero-Point Direction (BA, Acc, $R_+$, $R_-$).} On candidates with a consensus oracle direction $d^*_{sa} \in \{+, -\}$, each raw score predicts $+$ if $x_{sa} > 0$, $-$ if $x_{sa} < 0$, and is counted as incorrect if $x_{sa} = 0$. We report overall accuracy ($\text{Acc}$), recalls on consensus-positive ($R_+$) and consensus-negative ($R_-$) steps, and balanced accuracy $\text{BA} = (R_+ + R_-)/2$. Unsigned signals lacking a natural zero credit boundary (\Cref{sec:signals}) are excluded from direction evaluation.
    \item \textbf{Within-State Correct-vs.-Error Ranking.} Over mixed states containing both semantically valid steps $a^+ \in \mathcal{A}(s)$ and erroneous sibling steps $a^- \in \mathcal{A}(s)$, we compute the fraction of unordered valid-vs.-error pairs $(a^+, a^-)$ satisfying $x_{sa^+} > x_{sa^-}$, scoring ties ($x_{sa^+} = x_{sa^-}$) as $0.5$.
\end{itemize}

\textbf{Evaluation Support Convention.}\enspace
Because certain signals are undefined on a subset of items by construction (trajectory-contrast methods require valid reference trajectories for the problem, while \texttt{DCSD-Margin} requires a non-empty competing wrong answer at the step boundary), we never zero-fill missing scores. Instead, we align evaluation support with each comparison's goal: horizontal rankings across all 10 signals (\Cref{tab:olmo_qv,tab:step_correctness}) use the \emph{strict common valid support} where every signal is defined (further restricted to statistically resolved consensus signs for direction metrics, and to mixed valid/error states for semantic ranking), whereas cross-model transfer (\Cref{tab:cross_model}) uses the \emph{per-signal matched support} shared by OLMo and Qwen to maximize statistical power on identical steps.

\section{Evaluated Signals}
\label{sec:signals}

We evaluate 10 self-derived step-level credit assignment signals spanning the three families introduced in \Cref{sec:intro}, alongside a trajectory-level outcome baseline (\Cref{tab:signals}). All token-level signals are aggregated over the exact forced step tokens $a = (a_1,\dots,a_{|a|})$ via step-token mean to normalize for step length.

\begin{table*}[t]
\caption{Taxonomy of the 10 self-derived step-level credit assignment signals evaluated in \textsc{CA-VAL}, grouped into the three families from \Cref{sec:intro}. All signals are computed from forward passes of the frozen policy $\pi_\theta$ (plus independent reference rollouts for trajectory-privileged OPSD) without training an external PRM. ``Priv.\ Info'' denotes the privileged context conditioned on; ``Nat.\ Zero'' indicates whether $0$ is a theoretically meaningful sign threshold for positive vs.\ negative credit.}
\label{tab:signals}
\vskip 0.08in
\begin{center}
\begin{small}
\renewcommand{\arraystretch}{1.25}
\begin{tabular*}{\textwidth}{@{\extracolsep{\fill}}lllcc}
\toprule
\textbf{Family} & \textbf{Signal} & \textbf{Step-Level Definition (Tokens $j=1,\dots,|a|$)} & \textbf{Priv.\ Info} & \textbf{Nat.\ Zero} \\
\midrule
\multirow{3}{*}{\shortstack[l]{Intrinsic\\Uncertainty}}
  & \texttt{Ord-LogP} & $\frac{1}{|a|}\sum_j \log \pi_\theta(a_j \mid s, a_{<j})$ & None & $\times$ \\
  & \texttt{Entropy} & $\frac{1}{|a|}\sum_j H\bigl(\pi_\theta(\cdot \mid s, a_{<j})\bigr)$ \;(scored as $-\texttt{Entropy}$) & None & $\times$ \\
  & \texttt{RSI} & $\frac{1}{|a|}\sum_j \bigl(1 + \log \pi_\theta(a_j \mid s, a_{<j}) / H(\pi_\theta(\cdot \mid s, a_{<j}))\bigr)$ & None & $\times$ \\
\midrule
\multirow{5}{*}{\shortstack[l]{OPSD\\(Privileged\\Context)}}
  & \texttt{Ans-LogP} & $\frac{1}{|a|}\sum_j \log \pi_\theta(a_j \mid s, a_{<j}, y^*)$ & $y^*$ & $\times$ \\
  & \texttt{CPO} & $\frac{1}{|a|}\sum_j \bigl(\log \pi_\theta(a_j \mid s, a_{<j}, y^*) - \log \pi_\theta(a_j \mid s, a_{<j})\bigr)$ & $y^*$ & \checkmark \\
  & \texttt{CPO-Traj} & $\frac{1}{|a|}\sum_j \bigl(\log \pi_\theta(a_j \mid s, a_{<j}, \tau^+) - \log \pi_\theta(a_j \mid s, a_{<j})\bigr)$ & $\tau^+$ & \checkmark \\
  & \texttt{RLCSD-K1} & $\frac{1}{|a|}\sum_j \bigl(\log \pi_\theta(a_j \mid s, a_{<j}, \tau^+) - \log \pi_\theta(a_j \mid s, a_{<j}, \tau^-_1)\bigr)$ & $\tau^+, \tau^-_1$ & \checkmark \\
  & \texttt{RLCSD} & $\frac{1}{|a|}\sum_j \bigl(\log \pi_\theta(a_j \mid s, a_{<j}, \tau^+) - \operatorname{LME}_{k=1}^K \log \pi_\theta(a_j \mid s, a_{<j}, \tau^-_k)\bigr)$ & $\tau^+, \{\tau^-_k\}$ & \checkmark \\
\midrule
\multirow{2}{*}{\shortstack[l]{Belief\\Probes}}
  & \texttt{DCSD-Gold} & $\log \pi_\theta(y^* \mid s \oplus a) - \log \pi_\theta(y^* \mid s)$ & $y^*$ & \checkmark \\
  & \texttt{DCSD-Margin} & $\Delta\bigl[\log \pi_\theta(y^* \mid \cdot) - \operatorname{LSE}_{c \in \mathcal{C}(s)} \log \pi_\theta(c \mid \cdot)\bigr]_{s \to s\oplus a}$ & $y^*, \mathcal{C}(s)$ & \checkmark \\
\bottomrule
\end{tabular*}
\end{small}
\end{center}
\vskip -0.1in
\end{table*}

\paragraph{Model-Intrinsic Uncertainty Signals.}
This label-free family relies solely on ordinary forward passes of the frozen policy $\pi_\theta$ given state $s$. \texttt{Ord-LogP} computes the mean per-token log-probability $\frac{1}{|a|}\sum_j \log \pi_\theta(a_j \mid s, a_{<j})$, motivated by output-probability-based token reweighting in RLVR~\citep{huang2026direction}. \texttt{Entropy} computes the mean predictive token entropy $\frac{1}{|a|}\sum_j H(\pi_\theta(\cdot \mid s, a_{<j}))$ over the full vocabulary~\citep{wang2025beyond8020,yeo2026eapo}; we negate it ($-\texttt{Entropy}$) so that lower uncertainty corresponds to higher step credit. \texttt{RSI} (Relative Surprisal Index) normalizes token surprisal by local entropy, $\frac{1}{|a|}\sum_j (1 + \log \pi_\theta(a_j \mid s, a_{<j}) / H_j)$~\citep{lv2026rsi}, where higher values similarly indicate higher step credit.

\paragraph{OPSD with Privileged Context.}
On-policy self-distillation (OPSD) signals contrast the frozen policy under privileged context against a weaker or unconditioned reference~\citep{zhao2026opsd,hubotter2026sdpo,yang2026rlsd}. As an unsigned privileged-likelihood baseline, \texttt{Ans-LogP} computes the step-mean log-probability conditioned on the gold answer $y^*$.
\begin{itemize}
    \item \textbf{\texttt{CPO} Variants (Privileged vs.\ Unconditioned Policy).} Original \texttt{CPO}~\citep{xu2026cpo} (whose privileged-vs.-unconditioned log-probability contrast is likewise adopted by \texttt{RLSD}~\citep{yang2026rlsd}) takes the token-wise log-probability difference between gold-answer-conditioned $\pi_\theta(\cdot \mid s, a_{<j}, y^*)$ and unconditioned $\pi_\theta(\cdot \mid s, a_{<j})$, measuring whether knowing $y^*$ makes step $a$ more probable. \texttt{CPO-Traj} adopts the same \texttt{CPO} formulation, replacing the final-answer privilege $y^*$ with a complete correct reference trajectory $\tau^+$ drawn from an independent reference pool (\Cref{app:protocol}).
    \item \textbf{Contrastive \texttt{RLCSD} Variants (Positive vs.\ Negative Trajectories).} Rather than contrasting against the unconditioned policy, \texttt{RLCSD}~\citep{pan2026rlcsd} contrasts $\tau^+$-conditioned log-probabilities against incorrect reference trajectories $\{\tau^-_k\}_{k=1}^K$ ($K \in [2,4]$): \texttt{RLCSD-K1} contrasts $\tau^+$ against a single negative $\tau^-_1$, while full \texttt{RLCSD} contrasts $\tau^+$ against the per-token log-mean-exp ($\operatorname{LME}$) mixture over all $K$ negative trajectories.
\end{itemize}

\paragraph{Step-Boundary Answer-Belief Probes (\texttt{DCSD}).}
Rather than scoring intermediate step tokens, \texttt{DCSD} probes measure how committing to step $a$ shifts the policy's predictive belief over final answers at the step boundary~\citep{li2026dcsd}. Prompting the frozen policy to predict the final answer immediately after a state, \texttt{DCSD-Gold} computes the change in log-probability of the gold answer $y^*$ from $s$ to $s \oplus a$. \texttt{DCSD-Margin} forms a shared per-state pool of up to 8 non-equivalent competing answers $\mathcal{C}(s)$ and measures the shift in log-odds margin $\log \pi_\theta(y^* \mid \cdot) - \operatorname{LSE}_{c \in \mathcal{C}(s)} \log \pi_\theta(c \mid \cdot)$.

\paragraph{Trajectory-Level Outcome Baseline.}
For zero-point direction evaluation, we additionally include \texttt{Final Reward}, which assigns $+1$ or $-1$ to every step according to whether its original source trajectory reached the correct final answer.

\section{Step-Level Advantage ($Q-V$) Evaluation}
\label{sec:qv_results}

We first verify the statistical reliability of our dual-round MC oracles before evaluating all 10 self-derived step-level signals against OLMo-3-7B-Instruct's empirical advantage $\hat{y}_r(s,a) = \hat{Q}_r(s,a) - \hat{V}_r(s)$.

\subsection{Oracle Reliability and Consensus Direction}
\Cref{tab:oracle_consistency} summarizes the independent A--B replication across the full benchmark. On OLMo-3-7B-Instruct, $\hat{V}(s)$ and $\hat{Q}(s,a)$ replicate with Pearson correlations of $0.9977$ and $0.9978$, and the advantage difference $\hat{Q}-\hat{V}$ reaches $0.9580$; Qwen3-8B is even tighter ($0.9859$ for $\hat{Q}-\hat{V}$). These high A--B correlations confirm that our MC advantage estimates are highly stable and reproducible across independent runs. For sign direction, applying independent 95\% Newcombe intervals cleanly separates statistically resolved advantages from sampling noise: whenever both rounds determine a direction, they agree $99.3\%$ of the time on both models.

\begin{table}[t]
\caption{Reliability of independent dual-round MC oracles across the full benchmark. Brackets show 95\% stratified question-level bootstrap CIs.}
\label{tab:oracle_consistency}
\vskip 0.08in
\begin{center}
\begin{small}
\resizebox{\columnwidth}{!}{%
\begin{tabular}{lcc}
\toprule
\textbf{Oracle Reliability Metric} & \textbf{OLMo-3-7B-Instruct} & \textbf{Qwen3-8B (Non-Think)} \\
\midrule
$V(s)$ A--B Pearson & 0.9977 \scriptsize{[0.9966, 0.9984]} & 0.9987 \scriptsize{[0.9984, 0.9990]} \\
$Q(s,a)$ A--B Pearson & 0.9978 \scriptsize{[0.9968, 0.9985]} & 0.9989 \scriptsize{[0.9987, 0.9991]} \\
$Q-V$ A--B Pearson & 0.9580 \scriptsize{[0.9407, 0.9687]} & 0.9859 \scriptsize{[0.9807, 0.9892]} \\
\midrule
Exact Sign Agreement (\%) & 62.82 \scriptsize{[59.53, 66.07]} & 74.85 \scriptsize{[71.65, 78.03]} \\
Pairwise Non-Tie Agree (\%) & 72.90 \scriptsize{[69.07, 76.67]} & 81.18 \scriptsize{[77.68, 84.29]} \\
Cond.\ Same $|$ Both-Det.\ (\%) & 99.30 \scriptsize{[98.11, 100.0]} & 99.30 \scriptsize{[97.81, 100.0]} \\
\bottomrule
\end{tabular}%
}
\end{small}
\end{center}
\vskip -0.1in
\end{table}

\subsection{Main Advantage Alignment Results}
\Cref{tab:olmo_qv} compares all 10 self-derived signals on OLMo-3-7B-Instruct over their strict 10-signal common support (94 problems, 619 states, 1,367 candidates; \Cref{sec:metrics,app:protocol}). Two key findings stand out:

\begin{table*}[t]
\caption{Main $Q-V$ advantage evaluation on OLMo-3-7B-Instruct over the strict common support across all 10 signals (94 questions, 619 states, 1,367 candidates; consensus direction subset: 61 questions, 237 states, 360 candidates). Metrics use hierarchical question-level equal weighting with 95\% stratified bootstrap CIs (5,000 replicates; \Cref{app:protocol}). Note the severe sign skew in raw \texttt{CPO} and \texttt{CPO-Traj} ($R_+$ vs.\ $R_-$).}
\label{tab:olmo_qv}
\vskip 0.08in
\begin{center}
\begin{small}
\renewcommand{\arraystretch}{1.15}
\begin{tabular*}{\textwidth}{@{\extracolsep{\fill}}lccccc}
\toprule
\textbf{Signal} & \textbf{Cent.\ Pearson} & \textbf{Strict Pair (\%)} & \textbf{Cons.\ BA (\%)} & \textbf{Acc.\ (\%)} & \textbf{$R_+$ / $R_-$ (\%)} \\
\midrule
  \texttt{CPO} & +0.032 \scriptsize{[-0.10, +0.20]} & 52.7 \scriptsize{[47.0, 58.3]} & 50.3 \scriptsize{[44.2, 56.3]} & 46.7 & 13.4 / 87.2 \\
  \texttt{CPO-Traj} & +0.216 \scriptsize{[+0.01, +0.44]} & \textbf{57.1} \scriptsize{[52.0, 62.0]} & 53.2 \scriptsize{[49.5, 57.4]} & 48.7 & 8.2 / 98.2 \\
  \texttt{RLCSD-K1} & +0.136 \scriptsize{[+0.03, +0.24]} & 51.1 \scriptsize{[45.5, 56.5]} & 50.6 \scriptsize{[41.5, 59.6]} & 49.6 & 40.6 / 60.6 \\
  \texttt{RLCSD} & +0.126 \scriptsize{[-0.03, +0.31]} & 52.4 \scriptsize{[46.9, 57.7]} & \textbf{54.5} \scriptsize{[47.2, 61.9]} & 51.6 & 25.1 / 84.0 \\
  \texttt{DCSD-Margin} & \textbf{+0.246} \scriptsize{[+0.09, +0.40]} & 52.3 \scriptsize{[46.4, 58.1]} & 52.3 \scriptsize{[43.9, 61.2]} & 52.4 & 53.1 / 51.6 \\
  \texttt{DCSD-Gold} & +0.179 \scriptsize{[+0.04, +0.32]} & 52.9 \scriptsize{[47.7, 58.1]} & 50.0 \scriptsize{[41.0, 59.4]} & 50.2 & 51.5 / 48.5 \\
\midrule
\multicolumn{6}{l}{\textit{Unsigned Likelihood \& Uncertainty Signals (no natural zero-point direction)}} \\
  \texttt{Ord-LogP} & -0.050 \scriptsize{[-0.13, +0.03]} & 48.4 \scriptsize{[43.7, 53.5]} & --- & --- & --- \\
  \texttt{Ans-LogP} & -0.022 \scriptsize{[-0.12, +0.07]} & 48.5 \scriptsize{[43.2, 53.9]} & --- & --- & --- \\
  \texttt{Entropy} & -0.061 \scriptsize{[-0.14, +0.01]} & 50.9 \scriptsize{[45.6, 56.3]} & --- & --- & --- \\
  \texttt{RSI} & -0.003 \scriptsize{[-0.10, +0.09]} & 47.0 \scriptsize{[42.1, 52.1]} & --- & --- & --- \\
\midrule
\multicolumn{6}{l}{\textit{Trajectory-Level Outcome Baseline (Consensus Subset: 61 Q / 237 S / 360 C)}} \\
  \texttt{Final Reward} & --- & --- & 48.6 \scriptsize{[40.8, 56.6]} & 50.0 & 62.7 / 34.6 \\
\bottomrule
\end{tabular*}
\end{small}
\end{center}
\vskip -0.1in
\end{table*}

\paragraph{1. Modest within-state correlation, led by \texttt{DCSD-Margin} and \texttt{CPO-Traj}.}
Across all 10 signals, within-state centered Pearson with $\hat{Q}-\hat{V}$ remains modest. The strongest continuous trackers are \texttt{DCSD-Margin} ($r = +0.246$) and \texttt{CPO-Traj} ($+0.216$), followed by \texttt{DCSD-Gold} ($+0.179$), \texttt{RLCSD-K1} ($+0.136$), and \texttt{RLCSD} ($+0.126$). By contrast, \texttt{CPO} ($+0.032$) shows near-zero within-state linear association, with its 95\% CI spanning zero. Plain likelihoods (\texttt{Ord-LogP}, \texttt{Ans-LogP}) and intrinsic uncertainty signals (\texttt{Entropy}, \texttt{RSI}) are flat or slightly negative ($r \in [-0.061, -0.003]$). Strict pairwise ranking accuracy tells a consistent story: \texttt{CPO-Traj} leads at $57.1\%$, while all other signals sit near $47\%$--$53\%$.

\paragraph{2. Natural zero-point direction hovers near chance due to severe sign skew.}
Even signals with positive within-state correlation fail as signed step-level credit oracles at their natural zero threshold ($x_{sa} > 0$ vs.\ $x_{sa} < 0$). Consensus Balanced Accuracy (BA) ranges from $50.0\%$ (\texttt{DCSD-Gold}) to at most $54.5\%$ (\texttt{RLCSD}), statistically indistinguishable from chance ($50.0\%$). Inspecting $R_+$ and $R_-$ exposes why: \textbf{ranking ability and zero-point calibration are severely decoupled}. \texttt{CPO-Traj} outputs negative step-mean values almost ubiquitously ($R_- = 98.2\%$, $R_+ = 8.2\%$), and both \texttt{CPO} ($R_- = 87.2\%$, $R_+ = 13.4\%$) and \texttt{RLCSD} ($R_- = 84.0\%$, $R_+ = 25.1\%$) exhibit similar negative skew. Only \texttt{DCSD-Margin} ($R_+ = 53.1\%$, $R_- = 51.6\%$) and \texttt{DCSD-Gold} ($51.5\%$ / $48.5\%$) are approximately sign-symmetric, yet their accuracy remains near $50\%$--$52\%$. Notably, the outcome baseline \texttt{Final Reward} achieves only $48.6\%$ BA, confirming that trajectory-level outcome sign provides no reliable step-level direction credit.

\section{Step-Level Semantic Correctness Evaluation}
\label{sec:correctness}

Oracle advantage $Q-V$ measures how a step affects final-answer success under a given policy, which can diverge from local mathematical validity. We next evaluate whether self-derived credit signals can distinguish semantically valid reasoning steps from erroneous ones.

\subsection{Semantic Label Distribution}
\begin{figure}[t]
\centering
\includegraphics[trim=1pt 1pt 1pt 1pt,clip]{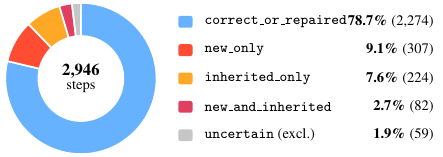}
\caption{Semantic label distribution across all 2,946 candidate steps (question-equal proportions; raw candidate counts in parentheses). Overall, 389 steps (11.9\%) introduce a new error, while 59 unresolved cases (1.9\%) are excluded from ranking evaluation.}
\label{fig:semantic_dist}
\vskip -0.1in
\end{figure}

\Cref{fig:semantic_dist} summarizes the consensus semantic annotations by GPT-6.1 sol and Gemini 4 hydrogen across all 2,946 candidate steps (\Cref{sec:axis2_semantic}). Nearly four-fifths of candidate steps are semantically valid or repair earlier mistakes ($78.7\%$), while $11.9\%$ ($389$ steps) introduce a new error and $7.6\%$ ($224$ steps) propagate only an inherited prefix error; the $59$ unresolved cases ($1.9\%$) are excluded from ranking evaluation.

\subsection{Within-State Correct-vs.-Error Ranking}
To enable an apples-to-apples horizontal ranking across all 10 signals (matching \Cref{tab:olmo_qv}), we evaluate within-state correct-vs.-error ranking on the strict common support of mixed states where every signal is defined: 51 problems, 151 states, and 204 pairs (149 involving a newly introduced error and 55 involving only an inherited error; \Cref{sec:metrics,app:protocol}). \Cref{tab:step_correctness} reports hierarchically weighted pairwise ranking accuracy on OLMo-3-7B-Instruct (ties scored as $0.5$).

\begin{table}[t]
\caption{Within-state correct-vs.-error pairwise ranking accuracy (\%) on OLMo-3-7B-Instruct over the strict common support across all 10 signals (51 problems, 151 mixed states, 204 pairs: 149 \texttt{new\_error} and 55 \texttt{inherited\_only}; ties scored as $0.5$). Brackets show 95\% stratified question-level bootstrap CIs.}
\label{tab:step_correctness}
\vskip 0.08in
\begin{center}
\begin{small}
\resizebox{\columnwidth}{!}{%
\begin{tabular}{lccc}
\toprule
\textbf{Signal} & \textbf{All Errors} & \textbf{New Error} & \textbf{Inherited Only} \\
\midrule
\texttt{CPO} & 59.1 \scriptsize{[48.5, 68.9]} & 58.3 \scriptsize{[46.4, 70.3]} & 55.6 \scriptsize{[37.0, 73.3]} \\
\texttt{CPO-Traj} & 60.4 \scriptsize{[50.1, 70.5]} & \textbf{64.1} \scriptsize{[52.0, 75.7]} & 48.8 \scriptsize{[32.3, 65.2]} \\
\texttt{RLCSD-K1} & 54.8 \scriptsize{[45.3, 64.5]} & 58.3 \scriptsize{[46.9, 69.5]} & 50.0 \scriptsize{[33.3, 66.7]} \\
\texttt{RLCSD} & 58.1 \scriptsize{[48.5, 67.7]} & 62.4 \scriptsize{[50.6, 73.6]} & 49.2 \scriptsize{[34.7, 64.5]} \\
\texttt{DCSD-Margin} & 57.7 \scriptsize{[47.6, 67.4]} & 59.3 \scriptsize{[48.1, 70.1]} & 57.1 \scriptsize{[39.5, 74.6]} \\
\texttt{DCSD-Gold} & 54.7 \scriptsize{[44.1, 65.0]} & 57.3 \scriptsize{[45.2, 68.9]} & 49.2 \scriptsize{[31.2, 67.4]} \\
\midrule
\texttt{Ord-LogP} & 61.1 \scriptsize{[49.9, 71.6]} & 57.2 \scriptsize{[43.8, 69.9]} & 68.7 \scriptsize{[51.6, 83.8]} \\
\texttt{Ans-LogP} & \textbf{65.8} \scriptsize{[55.3, 76.1]} & 60.0 \scriptsize{[47.4, 72.1]} & \textbf{69.1} \scriptsize{[51.3, 85.2]} \\
\texttt{Entropy} ($-$) & 56.6 \scriptsize{[45.6, 67.6]} & 55.0 \scriptsize{[42.4, 67.9]} & 57.1 \scriptsize{[39.6, 73.7]} \\
\texttt{RSI} ($+$) & 57.9 \scriptsize{[47.0, 68.1]} & 57.9 \scriptsize{[44.9, 70.7]} & 54.0 \scriptsize{[36.6, 70.5]} \\
\bottomrule
\end{tabular}%
}
\end{small}
\end{center}
\vskip -0.1in
\end{table}

The ranking order \textbf{inverts} relative to the $Q-V$ evaluation in \Cref{tab:olmo_qv}:
\begin{itemize}
    \item \textbf{Simple likelihoods win.} \texttt{Ans-LogP} achieves the highest overall pairwise accuracy at $65.8\%$, followed by \texttt{Ord-LogP} at $61.1\%$.
    \item \textbf{Specialized credit signals lag.} \texttt{CPO-Traj} ($60.4\%$), \texttt{CPO} ($59.1\%$), \texttt{RLCSD} ($58.1\%$), \texttt{DCSD-Margin} ($57.7\%$), \texttt{RLCSD-K1} ($54.8\%$), and \texttt{DCSD-Gold} ($54.7\%$) all underperform plain likelihood baselines.
    \item \textbf{Error-source specialization.} Splitting by error type reveals a sharp contrast: trajectory-contrast signals \texttt{CPO-Traj} ($64.1\%$) and \texttt{RLCSD} ($62.4\%$) lead on \texttt{new\_error} pairs while falling to chance on \texttt{inherited\_only} errors ($48.8\%$ and $49.2\%$), whereas \texttt{Ans-LogP} ($69.1\%$) and \texttt{Ord-LogP} ($68.7\%$) dominate on inherited errors.
\end{itemize}

\section{Cross-Model Generalization}
\label{sec:generalization}

A key question for RLVR practice is whether credit signal rankings observed on one model transfer to a stronger, differently trained backbone. To test transfer on identical reasoning steps, we evaluate Qwen3-8B in non-thinking mode on the same frozen step benchmark from \Cref{sec:benchmark_setup}, re-tokenizing every prefix and candidate step as a fresh Qwen intervention. We run independent MC estimation to obtain Qwen's own oracle advantage target $\hat{Q}-\hat{V}$ and construct an independent Qwen3-8B trajectory reference pool under the identical protocol. Because candidate steps originate from OLMo's rollout distribution, we evaluate Qwen's trajectory-privileged signals using the candidate-source-aligned positive reference $\tau^+_{\text{OLMo}}$ (while keeping Qwen's policy, MC targets, and negative references fixed). All comparisons below match the exact shared candidate or pair support between OLMo and Qwen (\Cref{app:protocol}).

\begin{table*}[t]
\caption{Cross-model generalization on the frozen step benchmark: OLMo-3-7B-Instruct vs.\ Qwen3-8B (non-thinking). Each row uses the per-signal matched support shared by OLMo and Qwen (so OLMo baselines differ slightly from the 10-signal common support in \Cref{tab:olmo_qv,tab:step_correctness}), evaluated against each model's \emph{own} independent MC $Q-V$ target with 95\% question-level bootstrap CIs and point differences $\Delta = \text{Qwen} - \text{OLMo}$. For trajectory-privileged signals ($\dagger$), Qwen uses the candidate-source-aligned positive reference $\tau^+_{\text{OLMo}}$ (while keeping Qwen's policy, MC targets, and negative references fixed).}
\label{tab:cross_model}
\vskip 0.08in
\begin{center}
\begin{small}
\renewcommand{\arraystretch}{1.15}
\begin{tabular*}{\textwidth}{@{\extracolsep{\fill}}l|ccc|ccc}
\toprule
 & \multicolumn{3}{c|}{\textbf{$Q-V$ Cent.\ Pearson}} & \multicolumn{3}{c}{\textbf{Step Correctness Pair Acc.\ (\%)}} \\
\textbf{Signal} & \textbf{OLMo [95\% CI]} & \textbf{Qwen [95\% CI]} & \textbf{$\Delta$} & \textbf{OLMo [95\% CI]} & \textbf{Qwen [95\% CI]} & \textbf{$\Delta$} \\
\midrule
\texttt{CPO} & +.038 \scriptsize{[-.031, +.115]} & +.038 \scriptsize{[-.005, +.083]} & +.001 & 57.5 \scriptsize{[50.1, 64.6]} & 53.9 \scriptsize{[47.0, 61.0]} & -3.5 \\
\texttt{CPO-Traj}$^\dagger$ & +.246 \scriptsize{[+.098, +.399]} & +.111 \scriptsize{[+.044, +.181]} & -.135 & 55.7 \scriptsize{[46.1, 65.4]} & 57.1 \scriptsize{[47.5, 66.5]} & +1.4 \\
\texttt{RLCSD-K1}$^\dagger$ & +.165 \scriptsize{[+.066, +.270]} & +.096 \scriptsize{[+.044, +.158]} & -.070 & 50.2 \scriptsize{[40.9, 60.2]} & 59.0 \scriptsize{[49.8, 68.4]} & +8.8 \\
\texttt{RLCSD}$^\dagger$ & +.179 \scriptsize{[+.043, +.326]} & +.119 \scriptsize{[+.047, +.200]} & -.060 & 52.0 \scriptsize{[42.4, 61.9]} & 53.6 \scriptsize{[43.7, 63.4]} & +1.6 \\
\texttt{DCSD-Gold} & +.134 \scriptsize{[+.018, +.254]} & +.244 \scriptsize{[+.124, +.368]} & +.110 & 55.2 \scriptsize{[47.9, 62.3]} & 48.8 \scriptsize{[41.3, 56.3]} & -6.4 \\
\texttt{DCSD-Margin} & +.204 \scriptsize{[+.014, +.373]} & +.254 \scriptsize{[+.105, +.425]} & +.050 & 55.6 \scriptsize{[46.8, 64.4]} & 50.0 \scriptsize{[41.0, 58.7]} & -5.6 \\
\midrule
\texttt{Ord-LogP} & -.066 \scriptsize{[-.118, -.018]} & +.025 \scriptsize{[-.042, +.093]} & +.092 & 58.7 \scriptsize{[51.3, 65.9]} & 62.4 \scriptsize{[54.7, 69.8]} & +3.7 \\
\texttt{Ans-LogP} & -.041 \scriptsize{[-.094, +.011]} & +.033 \scriptsize{[-.037, +.103]} & +.073 & 62.9 \scriptsize{[55.9, 70.1]} & 62.3 \scriptsize{[54.6, 70.0]} & -0.6 \\
\texttt{Entropy} & -.060 \scriptsize{[-.111, -.010]} & -.053 \scriptsize{[-.114, +.006]} & +.007 & 58.8 \scriptsize{[51.1, 66.3]} & 57.2 \scriptsize{[49.5, 64.9]} & -1.6 \\
\texttt{RSI} & -.035 \scriptsize{[-.098, +.025]} & +.158 \scriptsize{[+.038, +.268]} & +.192 & 57.6 \scriptsize{[50.0, 64.9]} & 57.1 \scriptsize{[49.2, 64.7]} & -0.4 \\
\bottomrule
\end{tabular*}
\end{small}
\end{center}
\vskip -0.1in
\end{table*}

\subsection{Cross-Model Transfer Findings}
\Cref{tab:cross_model} reveals both preserved signal structure and notable policy dependence across the two evaluation axes:

\paragraph{1. Trajectory-privileged signals (\texttt{CPO-Traj}, \texttt{RLCSD}) transfer with positive $Q-V$ correlation on Qwen3-8B, though attenuated.}
Evaluated with candidate-source-aligned positive references $\tau^+_{\text{OLMo}}$, all three trajectory-privileged signals retain statistically positive within-state $Q-V$ correlation on Qwen3-8B: \texttt{CPO-Traj} reaches $+0.111$, \texttt{RLCSD-K1} reaches $+0.096$, and \texttt{RLCSD} reaches $+0.119$. However, all three remain noticeably weaker than on OLMo ($+0.246$, $+0.165$, and $+0.179$), losing roughly one-third to one-half of their $Q-V$ correlation under cross-policy transfer. On within-state semantic step ranking, their point estimates hold or improve on Qwen ($53.6\%$--$59.0\%$ vs.\ $50.2\%$--$55.7\%$ on OLMo), though they still trail plain likelihood baselines (\texttt{Ord-LogP} and \texttt{Ans-LogP}).

\paragraph{2. Step-boundary belief probes (\texttt{DCSD}) strengthen on $Q-V$, while staying weak on semantics.}
Both belief-probe signals become the top $Q-V$ trackers on Qwen3-8B: \texttt{DCSD-Margin} rises from $+0.204$ to $+0.254$ ($\Delta = +0.050$) and \texttt{DCSD-Gold} rises from $+0.134$ to $+0.244$ ($\Delta = +0.110$). Because \texttt{DCSD} directly measures shifts in the target policy's own final-answer belief distribution at the step boundary rather than alignment with a reference trace $\tau^+$, it transfers cleanly without reference-source matching. However, its semantic step-ranking accuracy remains at chance on Qwen ($48.8\%$--$50.0\%$), confirming that answer-belief shifts track outcome likelihood rather than local proof validity.

\paragraph{3. Intrinsic likelihood and \texttt{RSI} strengthen on Qwen3-8B.}
Two label-free signals improve notably on Qwen3-8B's $Q-V$ target: \texttt{RSI} rises from $-0.035$ to $+0.158$ ($\Delta = +0.192$, $[+0.070, +0.318]$) and \texttt{Ord-LogP} shifts from $-0.066$ to $+0.025$ ($\Delta = +0.092$). On within-state semantic step ranking, plain likelihoods remain the most consistent performers across both models: \texttt{Ans-LogP} holds at $62.9\%$ (OLMo) vs.\ $62.3\%$ (Qwen) and \texttt{Ord-LogP} at $58.7\%$ vs.\ $62.4\%$, outperforming all specialized credit signals on Qwen.

\section{Related Work, Limitations, and Conclusion}
\label{sec:related_discussion}

\subsection{Related Work}
\paragraph{Process Supervision and Monte Carlo Credit Assignment.}
Step-level process reward models (PRMs) trained on human annotations~\citep{lightman2023lets} or automated Monte Carlo rollout completions~\citep{wang2024mathshepherd,setlur2024rewarding} improve mathematical verification and test-time search, while VinePPO~\citep{kazemnejad2024vineppo} uses on-policy MC value estimates directly inside PPO to reduce credit-assignment variance. Existing benchmarks evaluate trained reward models on response-level preferences~\citep{lambert2024rewardbench} or assess external PRMs and LLM critics on step-error localization~\citep{zheng2024processbench,song2025prmbench}. \textsc{CA-VAL} complements these efforts by directly evaluating \emph{self-derived, training-free signals} jointly against Monte Carlo oracle advantage ($Q-V$) and step-level semantic correctness.

\paragraph{Implicit Process Rewards and Self-Derived LLM Signals.}
Motivated by DPO's reward-policy duality~\citep{rafailov2023direct}, recent works derive implicit step-level rewards from log-probability ratios against a reference model~\citep{yuan2025free,cui2025process}, contrast the policy against privileged answers or reference rollouts via OPSD~\citep{zhao2026opsd,hubotter2026sdpo,yang2026rlsd,xu2026cpo,pan2026rlcsd}, track step-boundary answer-belief shifts~\citep{li2026dcsd}, or exploit token-level probability, entropy, and surprisal statistics to identify critical reasoning tokens during RLVR~\citep{wang2025beyond8020,huang2026direction,lv2026rsi,yeo2026eapo}. Our evaluation shows that while belief-shift probes (\texttt{DCSD}) and \texttt{RSI} retain partial correlation with $Q-V$, raw log-ratio and trajectory-contrast signals exhibit severe zero-point miscalibration, weak semantic alignment, and strong policy dependence.

\subsection{Limitations}
\label{sec:limitations}
Our study has four main limitations that point to natural extensions of the benchmark. First (\textbf{more data}), \textsc{CA-VAL} currently covers 173 bilingual math problems (2,946 candidate steps) due to the high cost of dual-round MC estimation; scaling to larger problem sets will tighten confidence intervals, particularly on smaller error subsets. Second (\textbf{more tasks}), we focus exclusively on verifiable mathematical reasoning, leaving extensions to code generation, formal theorem proving, and multi-hop logic for future work. Third (\textbf{more models}), our evaluation spans two 7B--8B open-weight models (OLMo-3-7B-Instruct and Qwen3-8B), with Qwen evaluated on frozen OLMo-origin step texts; testing larger scales, stronger reasoning models, and native on-policy candidates per model remains an important next step. Finally (\textbf{more signals}), we benchmark 10 representative training-free signals, leaving learned process reward models, hidden-state probes, newer self-derived estimators, and end-to-end RLVR training dynamics for future investigation.

\subsection{Conclusion and Future Work}
\label{sec:conclusion}

We introduced \textsc{CA-VAL}, the first direct, training-free benchmark for evaluating self-derived step-level credit assignment signals along two complementary axes: Monte Carlo oracle advantage ($Q-V$) and step-level semantic correctness. By separating signal fidelity from confounding RLVR training dynamics across 10 representative signals and two open-weight models, \textsc{CA-VAL} establishes a reproducible diagnostic standard for credit assignment research. Our empirical findings reveal a clear gap between prevailing assumptions and signal reality: existing self-derived signals achieve only modest within-state $Q-V$ correlation, suffer from severe zero-point sign skew, do not outperform plain likelihood on semantic error ranking, and exhibit pronounced policy dependence across model families.

These findings point to two clear directions for future work:
\begin{enumerate}
    \item \textbf{Closed-loop validation and deeper mechanistic analysis.} Future credit-assignment studies should not evaluate proposed signals solely through end-to-end RLVR benchmark improvements. Instead, new signals should be validated directly against step-level advantage and semantic correctness across multiple policies. In parallel, deeper mechanistic analyses are needed to disentangle why weakly aligned or noisy signals can still yield downstream RLVR gains, such as acting as implicit regularizers or stabilizing policy optimization rather than providing accurate step-level credit assignment.
    \item \textbf{Develop more reliable step-level credit signals.} None of the existing self-derived signals accurately captures both outcome advantage and local step correctness across models. Future work should explore cleaner and better-calibrated credit signals, such as fixing zero-point bias, combining complementary signals (e.g., belief shifts with local likelihood), or incorporating lightweight verification, so that models receive accurate credit at the step level.
\end{enumerate}

\section*{Impact Statement}
This paper presents an empirical evaluation benchmark and diagnostic analysis of step-level credit assignment signals for large language models. By exposing where self-derived credit signals diverge from Monte Carlo advantage estimates and local mathematical correctness, and where they fail to transfer across model families, our work aims to improve the scientific rigor and reliability of post-training algorithms for reasoning models. All evaluations are conducted offline on frozen open-weight models and mathematical reasoning problems; we identify no direct negative societal risks beyond standard considerations for automated reasoning systems.

\bibliography{references}
\bibliographystyle{icml2027}

\newpage
\appendix
\onecolumn
\section{Benchmark Construction and Statistical Protocol Details}
\label{app:protocol}

\paragraph{Problem Screening and Step Filtering.}
For problem selection (\Cref{sec:benchmark_setup}), we screen verifiable math problems via 16-rollout sampling and retain those with non-trivial empirical pass rates ($1/16$ to $15/16$ correct), forming a balanced bilingual pool of 200 problems (100 English, 100 Chinese). At each step-boundary state $s$, a two-round LLM review proposes 2--4 candidate next steps and performs an order-reversed pairwise verification pass to remove paraphrases, variable renamings, equivalent expressions, commutable reorderings, vague plans, and incomplete fragments, yielding 173 problems, 1,330 states, and 2,946 candidate steps (1,954 unordered sibling pairs).

\paragraph{Hierarchical Weighting and Stratified Bootstrap.}
For every evaluation scope (full available support, strict common support across all 10 signals, and matched cross-model supports), candidate weights are normalized within each valid state, state weights within each valid question, and question weights uniformly across all valid questions in that scope:
\begin{equation}
    w_{isa} = \frac{1}{N \cdot S_i \cdot C_{is}},
\end{equation}
where $N$ is the number of valid questions, $S_i$ the valid states in question $i$, and $C_{is}$ the valid candidates (or pairs) in state $s$. Missing signal scores are never zero-filled; states or questions with no valid observations for a given metric are omitted from its denominator. All 95\% confidence intervals use 5,000 percentile bootstrap replicates stratified by language (90 English, 83 Chinese) with a fixed random seed. For paired comparisons $\Delta$ between methods or models, both sides share identical question-level draw indices.

\paragraph{Newcombe--Wilson Direction Intervals.}
For each candidate $(s,a)$ in replicate $r \in \{A, B\}$, let $\hat{Q}_r = k_Q / M$ and $\hat{V}_r = k_V / M$ (with $M = 512$). Using independent 95\% Wilson score intervals $[l_Q, u_Q]$ and $[l_V, u_V]$, the Newcombe interval for $\hat{Q}_r - \hat{V}_r$ is
\begin{equation}
    [L_r, U_r] = \left[\hat{Q}_r - \hat{V}_r - \sqrt{(\hat{Q}_r - l_Q)^2 + (u_V - \hat{V}_r)^2},\; \hat{Q}_r - \hat{V}_r + \sqrt{(u_Q - \hat{Q}_r)^2 + (\hat{V}_r - l_V)^2}\right],
\end{equation}
following~\citet{newcombe1998interval}. We apply strict endpoint criteria ($L_r > 0 \Rightarrow +$, $U_r < 0 \Rightarrow -$, otherwise \texttt{unknown}) without arbitrary dead-zone cutoffs.

\paragraph{Trajectory Reference Pool Construction.}
To construct the trajectory reference pool without leakage, we draw up to 64 independent rollouts per problem (strictly disjoint from the MC A/B evaluation rollouts) and grade them with \texttt{Math-Verify 0.8.0} consistently across models. Problems lacking valid positive or negative reference trajectories are ignored.

\section{Final-Answer Judge Validation ($n = 500$)}
\label{app:judge_audit}
To verify the reliability of our \texttt{qwen3.8-flash} (non-thinking) final-answer grader (strict JSON schema plus exact \texttt{Decimal} numeric equivalence fallback when both extracted and gold answers are plain signed numeric literals), we drew a simple random sample of $n = 500$ rollouts from OLMo Round A (covering 143 problems and 426 states, including 37 length-truncated rollouts). Against blind reference grading, \texttt{qwen3.8-flash} achieved \textbf{98.2\%} agreement ($491/500$: 2 FP, 7 FN), outperforming rule-based \texttt{Math-Verify} at \textbf{92.2\%} ($461/500$: 6 FP, 33 FN) by $+6.0$ percentage points. The rule-based verifier's 33 false negatives stemmed primarily from reversed inequalities (e.g., $b<c<a$ vs.\ $a>c>b$), interval vs.\ inequality notation, radical/LaTeX formatting, angle unit conversions ($45^\circ$ vs.\ $\pi/4$), and multi-box answer extraction.

\section{Compute and Reproducibility Summary}
\label{app:repro}
Each model's dual-round MC evaluation comprises $4{,}276 \text{ groups} \times 512 \text{ rollouts} \times 2 \text{ rounds} = 4{,}378{,}624$ continuations (max 8,192 tokens) executed across 8 TP1 GPU replicas using vLLM 0.11.0 and PyTorch 2.8.0 with concurrent \texttt{qwen3.8-flash} final-answer grading. All summary tables, bootstrap draw indices, cross-validation splits, and verification scripts will be released alongside the benchmark upon publication.

\end{document}